%% file: main.tex
\documentclass[11pt]{article}
\usepackage{b3}
\usepackage{xspace}
\usepackage{multirow}
\usepackage{placeins}
\newcommand{\method}{\textsc{AfterMath}\xspace}
\title{AfterMath: Predicting 3D World Motion\\from Human and Robot Actions}
\author{\normalsize Suyu Ye\textsuperscript{*} \quad Yash Jangir\textsuperscript{*} \quad Tianmin Shu \quad Homanga Bharadhwaj}
\jhuinstitution{}
\jhucontact{{\ttfamily \{sye10, yjangir1, tianmin.shu, homanga\}@jhu.edu}\quad
  \textsuperscript{*}Equal contribution}
\jhulogos{\includegraphics[height=0.40in,trim=92.9 90.9 92.7 90.7,clip]{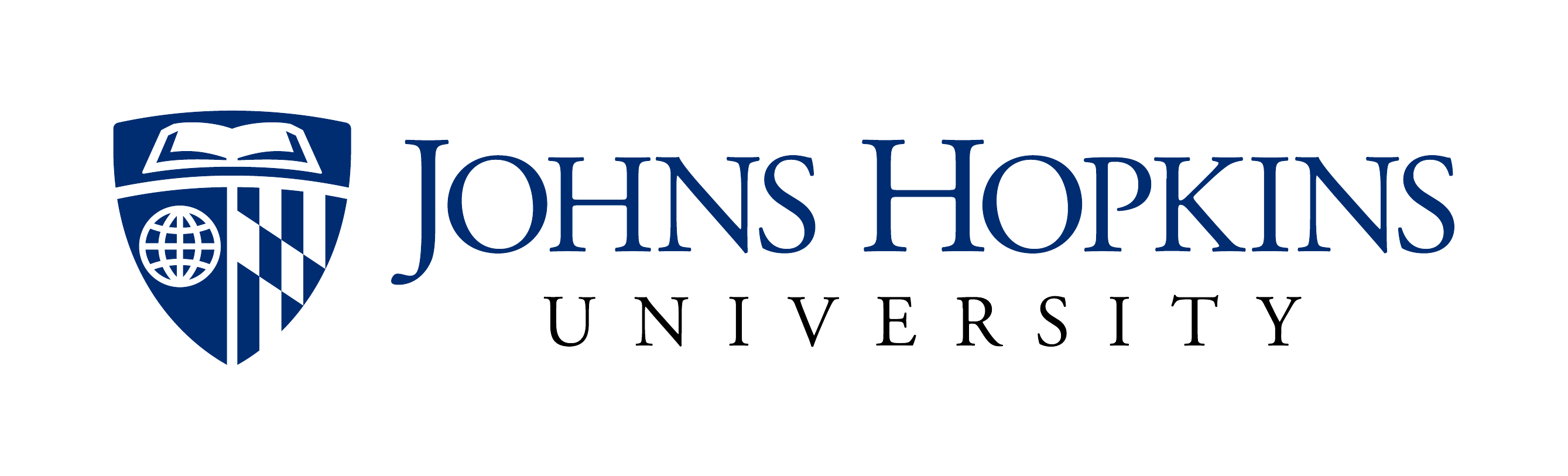}}
\jhuvenue{}
\jhurunningtitle{AfterMath}
\date{}
\hypersetup{pdftitle={AfterMath: Predicting 3D World Motion from Human and Robot Actions},
  pdfauthor={Suyu Ye, Yash Jangir, Tianmin Shu, Homanga Bharadhwaj}}
\begin{document}
\newgeometry{margin=1in,top=0.70in,headheight=18pt,headsep=16pt,footskip=32pt}
\tcbset{jhu title panel/.append style={top=3pt,bottom=3pt}}
\enlargethispage{\baselineskip}
\maketitle
\vspace{-\baselineskip}
\input{sec/0_abstract}
\begingroup
\setlength{\intextsep}{5pt}
\input{fig/teaser}
\endgroup
\restoregeometry
\input{sec/1_intro}
\input{sec/2_related}

\input{sec/3_setting}

\input{sec/3_method}

\input{sec/4_experiments}
\input{sec/5_results}

\input{sec/6_discussion}
{
    \small
    \bibliographystyle{unsrtnat}
    \bibliography{main}
}

\input{sec/X_suppl}

\end{document}

%% file: sec/0_abstract.tex
\begin{abstract}
Anticipating how the world will respond to our actions is a central aspect of physical intelligence. We study this problem through action-conditioned 3D point trajectory prediction: given an initial image, its 3D pointmap, and a sequence of intended human or robot motions, we predict how points in the scene will move. We present \textsc{AfterMath}, which repurposes a pretrained video diffusion backbone to forecast these trajectories in a single forward pass, without iterative denoising. On a single RTX PRO 6000 Blackwell, \textsc{AfterMath} forecasts 21 future frames in one second, with peak GPU memory usage of 8.7\,GB. We represent actions through the 3D surface geometry of human hands and robot arms, providing a common geometric input across embodiments. To predict the motion of objects over time, we jointly predict point displacement, velocity, and acceleration, with motion-aware supervision and consistency constraints among these predictions. We evaluate this formulation on human interaction videos and demonstrations from five robot embodiments. On out-of-distribution human evaluations, \textsc{\method{}} improves dynamics quality (DQS) by 53.3\% over state-of-the-art methods. It also reaches comparable dynamics quality with 4.6$\times$ fewer training epochs on the human benchmark. Finally, we translate human gestures performed without an object into predicted object trajectories that guide robot execution across five real-world manipulation tasks.
\par\smallskip\noindent
{\sffamily\bfseries\color{JHUHeritageBlue}Project Page:} \href{https://aftermathwm.github.io/}{aftermathwm.github.io}
\end{abstract}

%% file: fig/teaser.tex
\input{fig/hero}

%% file: fig/hero.tex
\begin{figure}[H]
    \centering
    \includegraphics[width=0.97\textwidth]{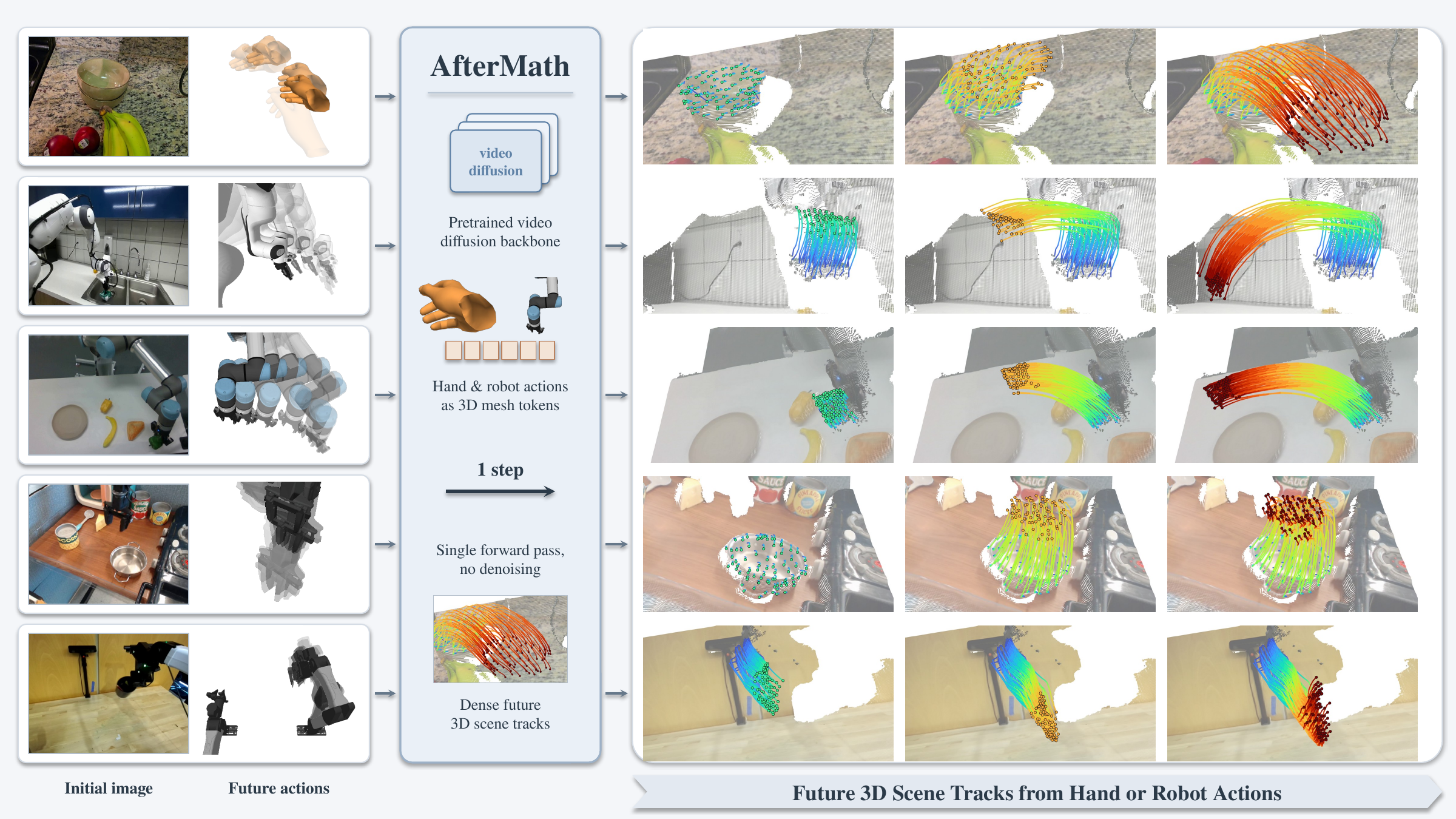}
    \caption{
        \textbf{\method{}: Action-conditioned 3D motion prediction from pretrained video models.}
        Given an initial RGB scene observation and a sequence of future human hand or robot-arm motions, \method{} leverages a pretrained video diffusion backbone to directly predict dense 3D point trajectories in a single forward pass, without iterative diffusion sampling. We demonstrate predictions across diverse human and robot interactions, illustrating how scene motion evolves in response to specified actions.
    }
    \label{fig:hero}
    \label{fig:teaser}
\end{figure}

%% file: sec/1_intro.tex
\section{Introduction}
\label{sec:intro}
\vspace{0.75\baselineskip}
\noindent\hfill\begin{minipage}{0.64\linewidth}
\raggedleft\small
\textit{``Prediction is not just one of the things your brain does. It is the primary function of the neocortex,
and the foundation of intelligence.''}\\
Jeff Hawkins, \textit{On Intelligence} (2004)
\end{minipage}\par
\vspace{\baselineskip}

Human physical intelligence relies fundamentally on our ability to anticipate how objects will move and respond to our actions \cite{flanagan2006control}. For example, returning a tennis serve requires anticipating both the ball's incoming trajectory and predicting how its motion will change in response to the racket's swing. Studies of human visuomotor control suggest that such prediction relies on learned expectations of physical dynamics and continuous visual feedback~\cite{land2000eye,zago2004internal,lascaleia2015hand}. Physical prediction is also central to \textit{intuitive physics}, our capacity to reason about how physical objects will behave through approximate mental simulation \cite{battaglia2013simulation,ullman2017mind}. Motivated by this view of physical prediction, we aim to model how the world responds to our actions through the future trajectories of points in 3D space.

Recent work has shown that 3D point trajectories provide a natural representation for physical prediction, capturing motion of objects over time while abstracting away visual appearance \cite{xiao2024spatialtracker}. They offer a unified representation of motion across rigid, articulated, and deformable objects, independent of the embodiment performing the action \cite{huang2026pointworld}. While existing 3D point tracking methods recover scene motion from observed videos \cite{nam2026trackcraft3r,jain2026trackeverything,lan2026track4d}, learning forward dynamics models requires predicting how those same scene points will move in response to actions before their outcomes are observed. For embodied agents, this ability is crucial for evaluating the consequences of potential actions and using those predictions to guide planning and decision making. We formulate this challenge as action-conditioned 3D point trajectory prediction: given a single RGB observation, its 3D pointmap, and a specified sequence of future human or robot hand motions, we predict the future 3D trajectories of points in the initial scene.

To address this challenge, our key insight is to leverage the rich priors over object motion and interactions learned by large-scale video generation models from vast amounts of video data. While pretrained video models model how scenes evolve over time, predicting how scenes respond to specific actions requires learning from physical interactions. Human interaction videos provide diverse examples of everyday physical interactions, while robot demonstrations show how objects respond to actions performed by different robotic embodiments. However, transferring these learned priors to action-conditioned 3D point trajectory prediction requires accommodating heterogeneous human and robot actions, learning from noisy reconstructed trajectories, and generalizing to unseen interactions. Therefore, it is crucial to develop a consistent geometric representation of actions that can be applied across different embodiments.

We introduce \method{}, a forward dynamics model that predicts how 3D scenes evolve in response to human or robot actions. As shown in Figure~\ref{fig:teaser}, we repurpose a video generation backbone for direct 3D motion prediction conditioned on human hand or robot-arm motions. By representing human hands and robot arms through their 3D surface pointcloud, we train a single model on both human and robot interactions. Combined with motion-aware trajectory supervision, our framework produces future 3D point trajectories in a single forward pass, without iterative diffusion sampling. We evaluate \method{} across diverse human and robot interactions, achieving 53.3\% and 15.8\% improvements in dynamics quality over state-of-the-art methods on out-of-distribution (OOD) human and robot evaluations, and demonstrating downstream robotic manipulation across five real-world tasks.

Our main contributions are summarized as follows:

\begin{itemize}

\item \textbf{Action-conditioned 3D motion prediction from video priors.}
We repurpose a pretrained video diffusion model for direct prediction of future 3D point trajectories conditioned on human or robot actions, achieving state-of-the-art performance on OOD human and robot evaluations.

\item \textbf{Geometric action conditioning across embodiments.} We introduce a shared geometric action-conditioning framework that enables consistent conditioning on human and robot actions across diverse embodiments.

\item \textbf{Motion-aware trajectory optimization.} We jointly predict point displacement, velocity, and acceleration with motion-aware weighting and kinematic consistency constraints to improve the accuracy and coherence of future 3D trajectories.

\item \textbf{Sample-efficient learning and efficient inference.} We achieve comparable dynamics quality to state-of-the-art methods with 4.6$\times$ fewer training epochs on unseen human videos, while predicting future 3D point trajectories in a single forward pass without iterative diffusion sampling. On a single RTX Pro 6000 Blackwell, \textsc{AfterMath} forecasts 21 future frames in one second, with peak GPU memory usage of 8.7 GB.\

\end{itemize}

%% file: sec/2_related.tex
\section{Related Work}
\input{fig/arch}
\label{sec:related}

\textbf{Point-cloud dynamics and forecasting.} Prior work has explored point-based representations for learning physical dynamics and predicting how objects respond to interactions. ParticleFormer~\cite{huang2025particleformer} and particle-grid neural dynamics~\cite{zhang2025pgnd} model rigid and deformable object interactions. More recently, PointWorld~\cite{huang2026pointworld} predicts 3D scene motion conditioned on robot actions, while 3DPWM~\cite{peri2026pointworldmodels} incorporates point-cloud completion for dynamics prediction. UniTAS~\cite{wang2026unitas} jointly models action generation and scene motion. Related approaches explore alternative prediction targets and conditioning signals, including 6-DoF object pose prediction in ObjectForesight~\cite{soraki2026objectforesight} and Grasping the Future \cite{soraki2026grasping}, language-guided 3D point trajectories in MolmoMotion~\cite{zhang2026molmomotion}, and sparse trajectory-conditioned prediction in PointZero~\cite{duisterhof2026pointzero}. TraceGen \cite{lee2026tracegen} learns to forecast 3D scene traces from human and robot videos, while $\mu_0$ \cite{lee2026mu0} predicts trajectories for selected interaction points, including points on hands, tools, and objects. Our work instead leverages pretrained video generation priors to directly predict scene-level 3D point trajectories conditioned on human or robot actions.\\

\noindent\textbf{Action-conditioned generation and control.}
Recent work has also explored conditioning video generation models on geometric representations of actions to predict the visual consequences of physical interactions. Dexterous World Models~\cite{kim2026dwm} conditions video generation on hand meshes, Robot-Factored World Models~\cite{kim2026robotfactored} uses rendered robot motion, Masked Visual Actions~\cite{alzayer2026maskedactions} uses partially revealed trajectories, and Doppel \cite{jangir2026render} combines rendered hand or robot motion with numerical action inputs. Kinema4D~\cite{xu2026kinema4d} jointly generates RGB and geometric observations conditioned on robot trajectories, while DeXplicit~\cite{lee2026dexplicit} predicts object motion and deformation in 3D to guide subsequent video generation. Beyond visual generation, motion trajectories have also been used to guide robotic manipulation. Track2Act~\cite{bharadhwaj2024track2act} and Im2Flow2Act~\cite{xu2025im2flow2act} translate predicted object motion into robot actions, while 3PoinTr~\cite{hung2026threepointr} uses 3D point trajectories for policy learning. 3DFlowAction~\cite{zhi20253dflowaction} predicts 3D object flow from a language instruction and uses it to plan robot actions. Dream2Flow~\cite{dharmarajan2026dream2flow} extracts 3D object trajectories from generated interaction videos and uses them as tracking targets for robot control. PointWAM~\cite{park2026pointwam} jointly predicts scene and hand trajectories before retargeting hand motions to robot actions. Our work instead focuses on forward dynamics prediction, directly predicting the 3D motion resulting from specified human or robot actions rather than generating future visual observations or actions.\\

\noindent\textbf{Video-based 3D tracking and diffusion priors.}
Recent advances in video-based 3D point tracking have made it possible to reconstruct detailed 3D scene motion from observed videos. SpatialTracker~\cite{xiao2024spatialtracker}, DELTA~\cite{ngo2025delta}, TAPIP3D~\cite{zhang2025tapip3d}, and SpatialTrackerV2~\cite{xiao2025spatialtrackerv2} leverage geometric representations and temporal correspondences to recover 3D point trajectories, while TrackEverything~\cite{jain2026trackeverything} maintains persistent 3D tracks across long video sequences. More recently, TrackCraft3R~\cite{nam2026trackcraft3r} repurposes a pretrained video diffusion backbone for 3D point tracking, while Track4D~\cite{lan2026track4d} explores alternative geometric trajectory representations. Extending beyond observed-video tracking, MotionForesight~\cite{bharadhwaj2026motionforesight} leverages pretrained video models for future 3D point trajectory prediction, while VPM~\cite{jeon2026vpm} jointly predicts future videos and 3D point trajectories. Building on TrackCraft3R's video-pretrained backbone and MotionForesight's masked-future formulation, we address the challenge of learning action-conditioned forward dynamics by integrating spatially grounded human and robot action representations into 3D motion prediction.

%% file: fig/arch.tex
\begin{figure*}[t]
    \centering
    \includegraphics[width=\textwidth]{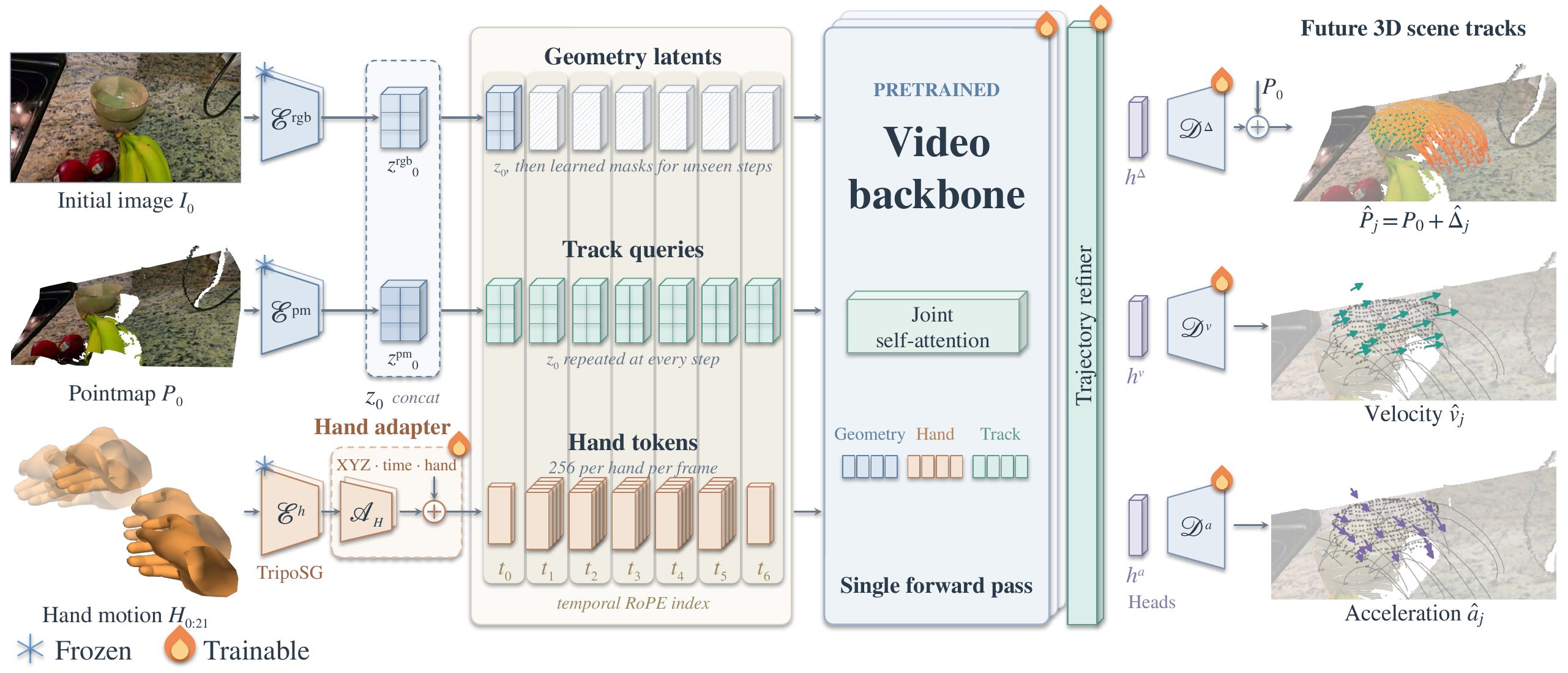}
    \caption{\textbf{\method{} architecture.}
    Given an initial RGB image, its corresponding 3D pointmap, and a sequence of future human hand or robot-arm motions, \method{} encodes scene geometry and action information into latent tokens. Spatially grounded action tokens are integrated with scene and query tokens through joint self-attention in a pretrained video diffusion backbone. The resulting features are first fused through a trajectory refinement module, followed by separate prediction heads for point displacement, velocity, and acceleration, producing future 3D scene trajectories in a single forward pass without iterative diffusion sampling.}
    \label{fig:arch}
\end{figure*}

%% file: sec/3_setting.tex
\section{Problem Formulation}
\label{sec:setting}

We formulate action-conditioned 3D point trajectory prediction as the task of modeling how a 3D scene evolves under a specified sequence of human or robot actions. The key distinction from forecasting is the conditioning on future actions: rather than modeling $p(S_{1:T}\mid S_0)$, we consider $p(S_{1:T}\mid S_0,A_{0:T})$, where $S_0$ denotes the observed context and $A_{0:T}$ denotes the specified action sequence. Additionally, rather than predicting future visual observations, we explicitly model scene motion through the 3D trajectories of points in the initial scene.

Formally, given an initial RGB image $I_0$, its corresponding 3D pointmap $P_0$, and a sequence of future human or robot actions $A_{0:T}$, our objective is to predict the future motion of scene points. For a set of query pixels $\mathcal{Q}=\{q_i\}_{i=1}^{N}$, the initial 3D points are defined as $\mathbf{x}_{i,0}=P_0(q_i)$. We predict their future trajectories in the coordinate frame of the initial observation as
\begin{equation}
    \hat{X}_{1:T}=f_{\theta}(I_0,P_0,A_{0:T};\mathcal{Q}),
\end{equation}
where $\hat{X}_t=\{\hat{\mathbf{x}}_{i,t}\}_{i=1}^{N}$ denotes the predicted 3D positions of the query points at time $t$, expressed in the initial observation's coordinate frame. We consider a single observed frame and $T=21$ future sampled frames. The complete future action sequence is provided as conditioning, while future scene observations are used only for offline supervision.

%% file: sec/3_method.tex
\section{\texorpdfstring{\method{}}{AfterMath}}
\label{sec:method}
We design \method{} around three key principles: leveraging pretrained video generation priors for 3D motion prediction, representing human and robot actions in a consistent geometric space, and explicitly modeling the kinematic structure of future point trajectories. Figure \ref{fig:arch} provides an overview of our model architecture, and we describe the key components below.

\subsection{Scene and Action Representations}
\label{sec:representations}
\textbf{Scene Representation.}
We encode the initial RGB image and its corresponding 3D pointmap using frozen pretrained encoders: the Wan2.1 VAE~\cite{wan2025wan} for RGB and the pointmap VAE from TrackCraft3R~\cite{nam2026trackcraft3r} for geometry. Both the pointmap and action geometry are expressed in the initial camera's coordinate frame and share a common normalization, ensuring spatial consistency between scene and action representations. The resulting latent representations are concatenated and patchified into scene tokens for the pretrained video backbone.\\

\noindent\textbf{Action Representation.}
To represent human and robot actions in a unified geometric space, we encode the surface pointcloud of hands and robot arms using a frozen TripoSG VAE encoder~\cite{li2025triposg}. At each timestep, we sample surface points and encode them into latent tokens associated with spatial anchors. Since TripoSG operates on independently centered and isotropically scaled shapes, we keep each mesh's original position and scale in the shared normalized scene coordinate system to preserve its spatial placement.

We also train an action adapter that uses hierarchical resampling and cross-attention to compress the geometric features into spatially anchored action tokens, each containing learned shape features with positional encodings of its surface anchor. We then incorporate scene-space anchor positions, mesh placement and temporal embeddings. The resulting action tokens are projected to the backbone's feature dimension and processed jointly with scene and query tokens through self-attention. This shared action representation allows us to train a single model on both human and robot data.

\input{fig/baseline_qualitative}
\subsection{Temporal Dynamics Prediction}
\label{sec:architecture}

We build our temporal dynamics predictor upon TrackCraft3R~\cite{nam2026trackcraft3r}, which repurposes a pretrained video diffusion backbone for 3D point tracking. While TrackCraft3R estimates 3D point trajectories for observed video sequences, our model conditions only on the initial scene observation and the specified future actions. For the RGB latents, we retain the initial frame while initializing future temporal slots with mask latents. For the initial pointmap latents, the same latent is repeated across all temporal slots, providing a consistent geometric reference for the points being predicted. The scene, action, and query tokens are jointly processed by the backbone to predict future 3D scene motion in a single forward pass, without iterative diffusion sampling.

\paragraph{3D Kinematic Trajectory Prediction.}
Accurately predicting future scene motion requires modeling not only where points move, but also how fast they move and how their motion changes over time. We therefore introduce a joint kinematic prediction framework that explicitly models displacement, velocity, and acceleration as 3D vector fields. For each query point and future timestep, our model predicts three vectors $\hat{\mathbf{d}}_{i,t}, \hat{\mathbf{v}}_{i,t}, \hat{\mathbf{a}}_{i,t} \in \mathbb{R}^3$,
representing displacement relative to the initial position, instantaneous velocity, and acceleration, respectively.

We first process the backbone features through a trajectory refinement module, followed by separate prediction heads for displacement, velocity, and acceleration. The predicted displacements are then anchored to the initial 3D query points to obtain future trajectories in the first-frame coordinate system. This formulation explicitly captures spatial motion and its temporal evolution, encouraging accurate and temporally coherent 3D forecasts. We describe the corresponding motion-aware supervision in Sec.~\ref{sec:training-objective}.

\subsection{Training Objective}
\label{sec:training-objective}

We train \method{} using dense 3D point trajectories generated by a teacher model with privileged information. These trajectories are reconstructed offline using the complete
video, while our model receives only the initial scene observation
and future actions. We jointly optimize the displacement, velocity,
and acceleration predictions through a motion-aware training
objective. 

\paragraph{Motion-Aware Supervision.}
Given ground-truth point trajectories $\mathbf{x}_{t,q}$, we
define displacement, velocity, and acceleration targets as
\begin{equation}
\mathbf{D}_{t,q} = \mathbf{x}_{t,q}-\mathbf{x}_{0,q},\quad
\mathbf{V}_{t,q} = \tfrac{\mathbf{x}_{t,q}-\mathbf{x}_{t-1,q}}{\Delta_t},\quad
\mathbf{A}_{t,q} = \tfrac{\mathbf{V}_{t,q}-\mathbf{V}_{t-1,q}}{\bar{\Delta}_t},
\end{equation}
where $\Delta_t$ denotes the temporal interval between consecutive
frames and $\bar{\Delta}_t$ is the average of neighboring intervals.
Each prediction is supervised using a weighted, scale-normalized
squared error. We apply motion-dependent weights that account for
point visibility and emphasize moving points, encouraging the model
to focus on dynamic scene regions rather than being dominated by
static background points.

\paragraph{Temporal Consistency.}
Beyond independently supervising displacement, velocity and acceleration,
we also enforce consistency between their predictions. Specifically,
the predicted velocity is constrained to agree with the temporal
derivative of the predicted displacement, while predicted
acceleration is constrained to agree with changes in predicted
velocity. These constraints encourage the predicted motion
representations to describe a coherent trajectory over time.

Our complete training objective is
\begin{equation}
\mathcal{L} = \lambda \Big[
\mathcal{L}_{D} + \mathcal{L}_{V} + \mathcal{L}_{A}
+ \beta \big(\mathcal{L}_{V}^{\mathrm{cons}} + \mathcal{L}_{A}^{\mathrm{cons}}\big)
\Big].
\end{equation}
where $\mathcal{L}_{D}$, $\mathcal{L}_{V}$, and $\mathcal{L}_{A}$
supervise the respective 3D motion vectors, and
$\mathcal{L}_{V}^{\mathrm{cons}}$ and
$\mathcal{L}_{A}^{\mathrm{cons}}$ enforce temporal consistency.
The coefficients $\lambda$ and $\beta$ balance the supervision
and consistency objectives.

%% file: fig/baseline_qualitative.tex
\begin{figure*}[t]
    \centering
    \includegraphics[width=\textwidth]{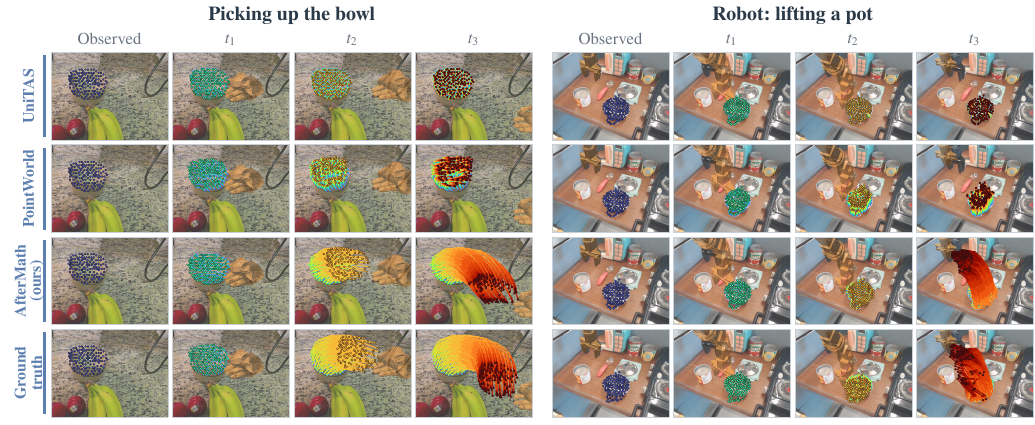}
    \caption{\textbf{Qualitative comparison of action-conditioned 3D point trajectory prediction.}
    Predicted scene motion from UniTAS, PointWorld, and \method{} across human bowl pickup (left) and robot pot lifting (right). We visualize predicted 3D point trajectories at three future timesteps alongside the initial observation, with teacher-reconstructed reference trajectories shown in the bottom row. \method{} substantially outperforms existing methods in capturing object motion, closely matching the spatial extent and temporal evolution of the reference trajectories.}
    \label{fig:baseline-qualitative}
\end{figure*}

%% file: sec/4_experiments.tex
\section{Experimental Setup}
\label{sec:experiments}

\input{fig/dataset}
\paragraph{Dataset Curation and Evaluation Splits.}
\label{sec:curation}
\label{sec:datasets}
Our dataset comprises 54,372 clips (Figure~\ref{fig:dataset}), including 18,080 human interactions from OakInk~\cite{yang2022oakink}, Something-Something V2~\cite{goyal2017something}, GigaHands~\cite{fu2025gigahands}, and Action100M~\cite{chen2026action100m}, and 36,292 robot interactions from ABC~\cite{allshire2026abc}, T-Rex~\cite{niu2026trex}, DROID~\cite{khazatsky2024droid}, RoboMIND~\cite{wu2025robomind}, and BridgeData V2~\cite{walke2023bridgedatav2}. Each clip contains one observed frame and 21 future frames with corresponding action geometry.  We generate dense 3D trajectory supervision using TrackEverything~\cite{jain2026trackeverything}, with depth and
camera geometry estimated using VGGT-$\Omega$~\cite{wang2026vggt}.
For human interactions, we reconstruct hand meshes using
HaWoR~\cite{zhang2025hawor}, while robot action geometry is
reconstructed from joint states and embodiment-specific kinematics.
We align both representations with the reconstructed scene and
apply quality filtering to retain valid interaction sequences.

We use 51,510 clips for training and 2,862 for validation, evaluating on 500 in-domain clips per domain and two fully held-out OOD benchmarks: 50 phone-recorded human interactions and 50 I2RT YAM robot clips collected from teleoperation. Further details on dataset composition, reconstruction, alignment, quality filtering, and evaluation details are provided in Appendix~\ref{app:curation}.

\input{tab/comparison}

\paragraph{Baselines.}
We compare \method{} against a stationary frame-zero predictor, which assumes that all points remain stationary; PointWorld~\cite{huang2026pointworld}; UniTAS~\cite{wang2026unitas}; Wan2.1-I2V~\cite{wan2025wan} followed by TrackEverything~\cite{jain2026trackeverything}; and Doppel \cite{jangir2026render}, a state-of-the-art video generation world model followed by TrackEverything. For the Wan2.1-I2V + TrackEverything baseline, we first generate future video frames from the initial observation and then recover 3D point trajectories from the generated sequence using TrackEverything. For Doppel, we condition video generation on the initial image, camera-aligned renderings of the hand or robot arm along its specified motion, and the corresponding numerical action inputs, and then apply TrackEverything to get the 3D point trajectories. We also evaluate two variants of \method{}, 
MSE, which predicts point displacements using a standard mean squared error objective, and D/V/A, which jointly predicts displacement, velocity, and acceleration using motion-aware supervision and kinematic consistency constraints. For D/V/A, we evaluate a model trained only on human data (Human D/V/A), a model trained only on robot data (Robot D/V/A), and a joint model trained on both (Joint D/V/A).

For a fair comparison, we evaluate PointWorld and UniTAS using both their original pretrained checkpoints and models retrained on our curated datasets, following their respective training recipes and matching the number of training epochs used by \method{}.
Both baselines receive the same reconstructed initial
scene points and fitted human-hand or robot-arm trajectories.
The stationary predictor and Wan2.1-I2V + TrackEverything
baseline are anchored to the reconstructed frame-zero points.
Each validation and test comparison includes models trained on the
corresponding domain, alongside the stationary and
pretrained video baselines.
On both robot benchmarks, we additionally evaluate the publicly released
PointWorld-L (trained on DROID and BEHAVIOR) and UniTAS (trained in simulation)
checkpoints zero-shot, without training on our data, each at its best valid setting and with no more inputs than our model. Because PointWorld-L's
training data includes DROID episodes from our robot validation set, and UniTAS
is initialized from a model pretrained on data that includes DROID and RoboMIND,
their robot-validation results are not strictly zero-shot; OOD Robot is unseen by both. Additional baseline implementation and training
details are provided in Appendix~\ref{app:baselines}.

\paragraph{Evaluation Protocol and Metrics.}
\label{sec:metrics}
We evaluate future 3D motion prediction using object-level Average Displacement Error (ADE), Final Displacement Error (FDE), and motion dynamics metrics including TVO, VVO, MoveF1, MoveIoU, and DQS. ADE and FDE are computed over future timesteps in teacher geometry units. Best and second-best results in each comparison table are highlighted in \textbf{bold} and \underline{underlined}, respectively, with ties determined at the displayed precision. Additional metric definitions and evaluation details are provided in Appendix~\ref{sec:app-metrics}.

\paragraph{Implementation.}
\label{sec:training-setup}
We initialize our backbone from TrackCraft3R and jointly fine-tune it with the action adapter and D/V/A prediction heads for 30 epochs. The model is trained on AWS Trainium2 chips using AdamW and a global batch size of 128, while keeping the pretrained encoders frozen. Further implementation and training details are provided in Appendix~\ref{sec:app-implementation}.

\paragraph{Using Predictions for Downstream Tasks.}
\label{sec:downstreamexperimentations}

As shown in Figure~\ref{fig:downstream}, we leverage \method{} for downstream robotic manipulation by translating human gestures into object motion trajectories. A user can specify a task by demonstrating the intended hand motion without the target object present. We reconstruct the 3D hand mesh trajectory from this demonstration and condition \method{} on the reconstructed hand motion and an initial observation of the target scene. The model predicts the resulting 3D object point trajectories, which are subsequently converted into robot motions for task execution. Additional implementation details and experimental protocols are provided in Appendix~\ref{app:downstream}.

\begin{figure}[t]
  \centering
  \includegraphics[width=0.90\columnwidth]{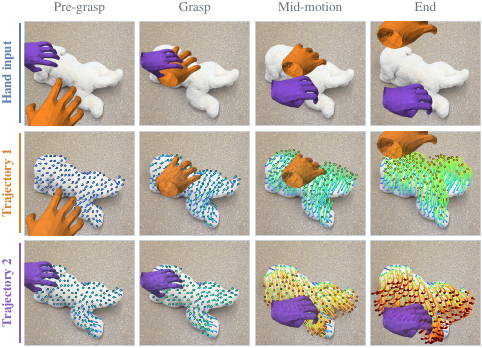}
  \caption{\textbf{Counterfactual hand actions.}  
  Given the same initial image, \method{} predicts how the plush toy would move under two different future hand trajectories. In Trajectory~1, the hand lifts the toy as in the original recording. Trajectory~2 uses a grasp-and-drag motion from a separate recording of the same toy. Columns show the pre-grasp, grasp, mid-motion, and final stages of each action.}
  \label{fig:counterfactual}
\end{figure}

%% file: fig/dataset.tex
\begin{figure}[t]
    \centering
    \includegraphics[width=.49\linewidth,trim=0 81.36bp 0 0,clip]{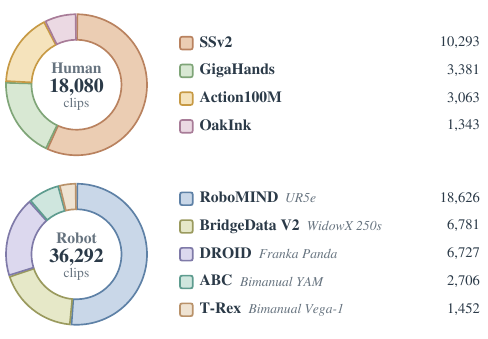}\hfill
    \includegraphics[width=.49\linewidth,trim=0 0 0 81.36bp,clip]{fig/dataset_pies_v2.pdf}
    \caption{\textbf{Dataset composition.}
    We curate 54,372 interaction clips from four human interaction datasets and five robot demonstration datasets, comprising 18,080 human and 36,292 robot clips.}
    \label{fig:dataset}
\end{figure}

%% file: tab/comparison.tex
\begin{table*}[t]
  \centering
  \small
  \setlength{\tabcolsep}{1.5pt}
  \renewcommand{\arraystretch}{0.92}
  \caption{Out-of-distribution forecasting on OOD Human (50 videos).}
  \label{tab:comparison-phone-ood}
  \begin{tabular*}{\textwidth}{@{\extracolsep{\fill}}lccccccc@{}}
    \toprule
    Method & Obj. ADE $\downarrow$ & Obj. FDE $\downarrow$ & TVO $\uparrow$ & VVO $\uparrow$ & MoveF1 $\uparrow$ & MoveIoU $\uparrow$ & DQS $\uparrow$ \\
    \midrule
    Stationary & 0.0955 & 0.2399 & 0.008 & 0.000 & 0.012 & 0.016 & 0.002 \\
    PointWorld & 0.0838 & 0.1983 & 0.208 & 0.136 & 0.738 & 0.334 & 0.362 \\
    UniTAS & 0.0980 & 0.2380 & 0.051 & 0.042 & 0.556 & 0.129 & 0.152 \\
    Wan2.1-I2V + TE & 0.1187 & 0.2448 & 0.151 & 0.071 & 0.691 & 0.345 & 0.296 \\
    Doppel + TrackEverything & 0.1057 & 0.2159 & 0.154 & 0.095 & 0.607 & 0.294 & 0.283 \\
    \midrule
    \textbf{AfterMath} (MSE) & 0.0880 & 0.2084 & 0.139 & 0.113 & 0.560 & 0.235 & 0.257 \\
    \textbf{AfterMath} (Human D/V/A) & \underline{0.0804} & \underline{0.1770} & \underline{0.275} & \underline{0.247} & \underline{0.885} & \underline{0.471} & \underline{0.468} \\
    \textbf{AfterMath} (Joint D/V/A) & \textbf{0.0765} & \textbf{0.1674} & \textbf{0.364} & \textbf{0.306} & \textbf{0.921} & \textbf{0.563} & \textbf{0.555} \\
    \bottomrule
  \end{tabular*}
\end{table*}

\begin{table*}[t]
  \centering
  \small
  \setlength{\tabcolsep}{1.5pt}
  \renewcommand{\arraystretch}{0.92}
  \caption{Out-of-distribution forecasting on OOD Robot (50 clips).}
  \label{tab:comparison-robot-ood}
  \begin{tabular*}{\textwidth}{@{\extracolsep{\fill}}lccccccc@{}}
    \toprule
    Method & Obj. ADE $\downarrow$ & Obj. FDE $\downarrow$ & TVO $\uparrow$ & VVO $\uparrow$ & MoveF1 $\uparrow$ & MoveIoU $\uparrow$ & DQS $\uparrow$ \\
    \midrule
    Stationary & 0.0900 & 0.2068 & 0.007 & 0.002 & 0.032 & 0.016 & 0.007 \\
    PointWorld & 0.0847 & 0.1819 & 0.195 & 0.114 & 0.935 & 0.395 & 0.392 \\
    UniTAS & 0.0852 & 0.1941 & 0.102 & 0.059 & 0.494 & 0.202 & 0.209 \\
    Wan2.1-I2V + TE & 0.1800 & 0.2842 & 0.121 & 0.050 & 0.773 & 0.367 & 0.259 \\
    Doppel + TrackEverything & 0.0851 & 0.1792 & 0.273 & 0.220 & 0.826 & 0.426 & 0.444 \\
    \midrule
    PointWorld-L (released) & 0.0859 & 0.1962 & 0.123 & 0.101 & 0.722 & 0.249 & 0.282 \\
    UniTAS (released) & 0.0850 & 0.1988 & 0.051 & 0.031 & 0.203 & 0.088 & 0.090 \\
    \midrule
    \textbf{AfterMath} (MSE) & \underline{0.0806} & \underline{0.1764} & 0.206 & 0.167 & 0.810 & 0.370 & 0.367 \\
    \textbf{AfterMath} (Robot D/V/A) & \textbf{0.0759} & \textbf{0.1720} & \textbf{0.315} & \underline{0.247} & \textbf{0.972} & \underline{0.515} & \textbf{0.516} \\
    \textbf{AfterMath} (Joint D/V/A) & 0.0828 & 0.1806 & \underline{0.307} & \textbf{0.259} & \underline{0.966} & \textbf{0.533} & \underline{0.514} \\
    \bottomrule
  \end{tabular*}
\end{table*}

%% file: sec/5_results.tex
\section{Results and Ablation}
\label{sec:results}
\input{fig/scaling}
\input{fig/downstream}

\noindent\textbf{Comparison with Baselines.}
\label{sec:baseline-results}
Table \ref{tab:comparison-phone-ood} and Table \ref{tab:comparison-robot-ood} present our out-of-distribution (OOD) evaluations of different variants of \method{} compared to baselines. Across both OOD benchmarks, \method{} trained only on human data and only on robot data outperform all baselines across all seven metrics on their respective OOD benchmarks. The large gains over PointWorld \cite{huang2026pointworld}, which also predicts 3D motion conditioned on actions, suggest that combining a video-pretrained backbone with motion-aware prediction heads improves both object displacement accuracy and the quality of the predicted dynamics. We also outperform Doppel \cite{jangir2026render}, a state-of-the-art video world model, suggesting that predicting 3D point trajectories directly is more effective for predicting object motion than recovering those trajectories from generated video.                                                                             Furthermore, our shared geometric representation of human and robot actions allows us to scale up training by training jointly on human and robot data. On OOD Human, adding robot data improves all seven metrics over training on human data alone. On OOD Robot, the same jointly trained model achieves dynamics quality comparable to that of the model trained only on robot data. We observe similarly strong improvements across the validation benchmarks, with detailed results provided in Appendix~\ref{sec:app-metrics}. We further investigate the role of action conditioning by progressively masking future hand poses at inference, with results in Appendix~\ref{app:masking}. We additionally evaluate alternative action representations, such as keypoint-based conditioning, in Appendix~\ref{app:keypointablation}. \\

\noindent\textbf{Downstream Tasks and Counterfactual Predictions.}
\label{sec:downstream-results}
Figure~\ref{fig:downstream} presents qualitative results across five real-world robotic manipulation tasks: closing a laptop, sliding a box, picking and placing a cup, wiping a spill with a cloth, and handing a bottle between two robot arms. Given human gestures demonstrated without the objects present, \method{} predicts the corresponding object trajectories, which are then used to guide robotic execution across diverse manipulation scenarios. We further demonstrate counterfactual prediction in Figure~\ref{fig:counterfactual}, where \method{} predicts distinct object motions from the same initial scene conditioned on different hand trajectories. Additional implementation details, downstream evaluations, and counterfactual visualizations are provided in Appendix~\ref{app:downstream}.\\

\noindent\textbf{Limitations of ADE.}
Figure~\ref{fig:scaling} highlights an important limitation of ADE as a metric for evaluating predicted motion dynamics. While UniTAS achieves lower ADE with additional training, its dynamics quality (DQS) deteriorates, showing that improvements in positional accuracy do not necessarily reflect better motion prediction. This is further evident in Tables~\ref{tab:comparison-phone-ood} and~\ref{tab:comparison-robot-ood}, where the stationary baseline achieves competitive ADE despite predicting no motion. Additionally, the qualitative comparisons in Figure~\ref{fig:baseline-qualitative} further illustrate the limitation of this metric, as UniTAS and PointWorld significantly underestimates object motion compared to the reference trajectories. Therefore, it is important to evaluate motion dynamics alongside displacement-based metrics.\\

\noindent\textbf{Benefits of Video Motion Priors and D/V/A Loss.}
As shown in Figure \ref{fig:scaling}, compared to other baselines,\method{} achieves substantially higher dynamics quality (DQS) early in training, reaching comparable performance to PointWorld with 4.6$\times$ fewer training epochs, and exhibits reduced performance variability as training progresses. Furthermore, our D/V/A formulation substantially improves dynamics prediction over MSE, increasing DQS from 0.257 to 0.468 on OOD human videos while also reducing object-level ADE and FDE. These results highlight the effectiveness of utilizing video motion priors in our approach as well as the benefit of the D/V/A loss in achieving more accurate motion prediction.

%% file: fig/scaling.tex
\begin{figure}[t]
  \centering
  \includegraphics[width=0.7\linewidth]{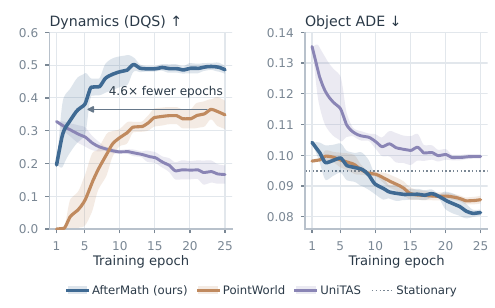}
  \caption{OOD Human dynamics and object error across training epochs for AfterMath, PointWorld, and UniTAS.}
  \label{fig:scaling}
\end{figure}

%% file: fig/downstream.tex
\begin{figure*}[t]
  \centering
  \includegraphics[width=\textwidth]{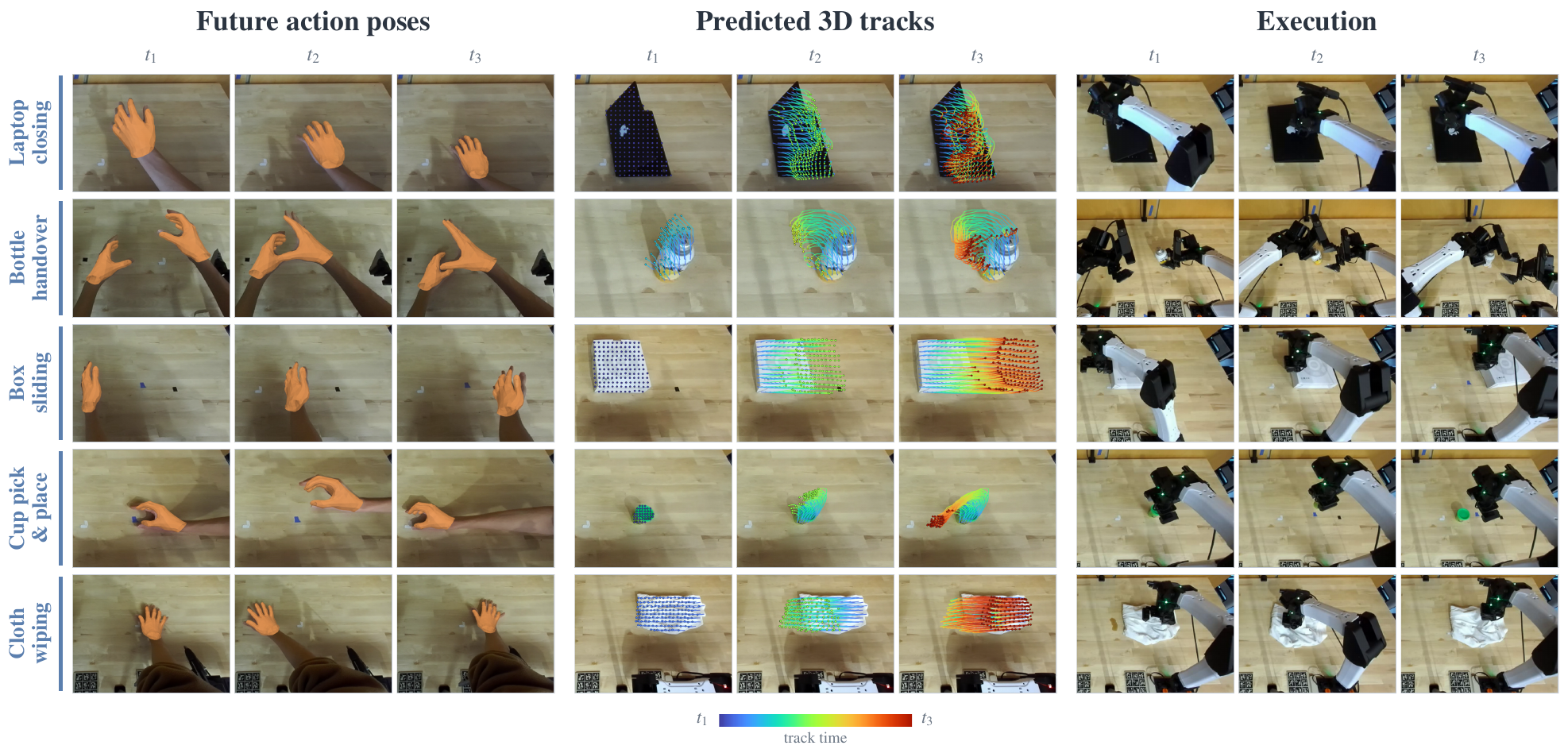}
  \caption{\textbf{From human gestures to robot execution.} Left: future action poses, i.e. a recorded human gesture performed without the object, with fitted MANO hand meshes. Middle: 3D object tracks that our model predicts from a single image of the scene and the hand poses, projected into the image. Right: the YAM robot executing the predicted motion open loop. The end effector and the manipulated object are highlighted. Columns $t_1$--$t_3$ are illustrative keyframes: initial, during interaction, after.}
  \label{fig:downstream}
\end{figure*}

%% file: sec/6_discussion.tex
\section{Discussion, Limitations, and Conclusion}
\label{sec:discussion}

We presented \method{}, a forward dynamics model that leverages pretrained video generation priors and motion dynamics objectives to predict future 3D point trajectories conditioned on human or robot actions. We demonstrate \method{}'s effectiveness across both in-distribution validation and challenging out-of-distribution benchmarks. Our analysis further highlights a critical limitation of conventional trajectory metrics such as ADE and FDE: improvements in positional accuracy do not necessarily reflect more accurate modeling of underlying motion dynamics. On independently recorded, in-the-wild videos, \method{} achieves comparable dynamics quality with up to $4.6\times$ fewer training epochs, highlighting its efficient dynamics learning. Furthermore, our framework supports joint training across heterogeneous robot datasets, enabling a shared model for multi-embodiment future motion prediction. Despite these strengths, our training paradigm relies on teacher-generated supervision, whose biases and inaccuracies may propagate into the model's predictions. Errors from interdependent components of our data curation pipeline can also accumulate and affect supervision quality. Moreover, our model relies on reasonably accurate hand pose estimates, as errors in the specified actions can lead to incorrect predictions of future object trajectories. Finally, since our model is trained without paired cross-embodiment data or explicit cross-embodiment supervision, zero-shot generalization to entirely unseen embodiments remains beyond its current scope. These limitations motivate future work toward more robust supervision, improved action representations, and cross-embodiment generalization.

\section*{Acknowledgments}
We thank Amazon Science for access to Trainium accelerators for model training.

%% file: sec/X_suppl.tex
\clearpage
\appendix
\section*{Appendix}
\suppressfloats[t]

\section{Baseline Implementation and Training}
\label{app:baselines}

To ensure a fair comparison to our method, we evaluate the baselines trained on our training data in addition to the released versions of the baselines. This section describes the implementation and training of the baselines in more detail.

\paragraph{Action inputs for baselines trained on our data.}
During training, PointWorld and UniTAS are conditioned on 3D trajectories of points tracked on the human hand or robot arm by TrackEverything~\cite{jain2026trackeverything}. At evaluation, future scene observations are unavailable as inputs, so teacher-derived action trajectories cannot be used. We therefore provide both baselines with trajectories of points sampled from the same fitted hand or robot-arm meshes used by \method{}, ensuring that all methods receive action conditioning derived from the same underlying geometry.

\paragraph{Released models.}
In Table \ref{tab:comparison-robot-ood}, the rows labeled released show how well the published weights of the baselines predict 3D trajectories of points.
For PointWorld, we use the large model trained on DROID and
BEHAVIOR. For UniTAS, we use the model trained to predict 3D scene motion
across three simulation benchmarks (RoboTwin, LIBERO, and VLABench).

\paragraph{Video generation and track alignment.}
Wan2.1-I2V-14B receives the initial image and a text prompt. For
human validation we derive prompts from the dataset action annotations.
For robot validation we use the prompt supplied with each clip.
All 50 OOD Robot clips use the prompt \textit{A robot arm manipulates an
object on the table.} We generate 81 frames at 16\,fps with 50 UniPC
steps, guidance scale 5, and shift 3. To align the TrackEverything output to the observed scene,
we fit one similarity transform to the frame-zero 3D correspondences
and apply it at every timestep. On validation clips we score Wan only on
object queries with a returned track. We evaluate Doppel~\cite{jangir2026render} using the released Doppel-8 checkpoint. In addition to the initial RGB frame, we provide camera-aligned, skin-tone MANO renders and fitted wrist and finger poses on OOD Human. On OOD Robot, we provide calibrated renders of both YAM arms and their recorded joint and gripper states. We then apply TrackEverything to recover the tracks from the predicted video like the Wan2.1-I2V-14B baseline.

\section{Evaluation Metrics and Protocol}
\label{sec:app-metrics}

\paragraph{Clips and query points.}
For the validation evaluation, we sample 500 clips from the human validation and 500 clips from the robot validation set. The results of these evaluations are shown in Table \ref{tab:comparison-human} and Table \ref{tab:comparison-robot}. For OOD evaluation we use
all 50 phone-recorded human clips and all 50 I2RT YAM robot clips. Each
robot clip spans 4.2 seconds at 0.2-second intervals. Within each clip, we evaluate methods on the same set of up to 2,048 points on the object in the initial frame. For Wan, validation scores use the points for which it returns a track.

\begin{table*}[t]
  \centering
  \small
  \setlength{\tabcolsep}{1.5pt}
  \renewcommand{\arraystretch}{0.92}
  \caption{Human validation on 500 clips, with one clip per recording.}
  \label{tab:comparison-human}
  \label{tab:comparison}
  \begin{tabular*}{\textwidth}{@{\extracolsep{\fill}}lccccccc@{}}
    \toprule
    Method & Obj. ADE $\downarrow$ & Obj. FDE $\downarrow$ & TVO $\uparrow$ & VVO $\uparrow$ & MoveF1 $\uparrow$ & MoveIoU $\uparrow$ & DQS $\uparrow$ \\
    \midrule
    Stationary & 0.0835 & 0.1690 & 0.014 & 0.004 & 0.056 & 0.033 & 0.019 \\
    PointWorld & 0.0671 & 0.1267 & 0.375 & 0.251 & \underline{0.929} & 0.565 & 0.561 \\
    UniTAS & 0.0736 & 0.1441 & 0.214 & 0.146 & 0.746 & 0.362 & 0.375 \\
    Wan2.1-I2V + TE & 0.1374 & 0.2259 & 0.131 & 0.074 & 0.844 & 0.399 & 0.292 \\
    \midrule
    \textbf{AfterMath} (MSE) & 0.0632 & 0.1143 & 0.376 & 0.291 & 0.901 & 0.545 & 0.549 \\
    \textbf{AfterMath} (Human D/V/A) & \underline{0.0624} & \underline{0.1107} & \underline{0.405} & \underline{0.341} & 0.923 & \underline{0.590} & \underline{0.578} \\
    \textbf{AfterMath} (Joint D/V/A) & \textbf{0.0603} & \textbf{0.1072} & \textbf{0.440} & \textbf{0.372} & \textbf{0.934} & \textbf{0.615} & \textbf{0.610} \\
    \bottomrule
  \end{tabular*}
\end{table*}

\begin{table*}[t]
  \centering
  \small
  \setlength{\tabcolsep}{1.5pt}
  \renewcommand{\arraystretch}{0.92}
  \caption{Robot validation on 500 clips, with one clip per recording.}
  \label{tab:comparison-robot}
  \begin{tabular*}{\textwidth}{@{\extracolsep{\fill}}lccccccc@{}}
    \toprule
    Method & Obj. ADE $\downarrow$ & Obj. FDE $\downarrow$ & TVO $\uparrow$ & VVO $\uparrow$ & MoveF1 $\uparrow$ & MoveIoU $\uparrow$ & DQS $\uparrow$ \\
    \midrule
    Stationary & 0.1309 & 0.2532 & 0.006 & 0.002 & 0.035 & 0.013 & 0.008 \\
    PointWorld & 0.0832 & 0.1609 & 0.465 & 0.308 & 0.948 & 0.532 & 0.635 \\
    UniTAS & 0.0873 & 0.1684 & 0.400 & 0.319 & 0.743 & 0.469 & 0.514 \\
    Wan2.1-I2V + TE & 0.1740 & 0.2962 & 0.118 & 0.064 & 0.811 & 0.341 & 0.259 \\
    \midrule
    PointWorld-L (released) & 0.0976 & 0.1773 & 0.478 & 0.386 & 0.890 & 0.574 & 0.612 \\
    UniTAS (released) & 0.1203 & 0.2310 & 0.156 & 0.116 & 0.632 & 0.251 & 0.271 \\
    \midrule
    \textbf{AfterMath} (MSE) & \underline{0.0524} & \underline{0.0896} & 0.704 & 0.594 & 0.963 & 0.762 & 0.812 \\
    \textbf{AfterMath} (Robot D/V/A) & \textbf{0.0507} & \textbf{0.0871} & \textbf{0.742} & \textbf{0.637} & \textbf{0.972} & \textbf{0.787} & \textbf{0.839} \\
    \textbf{AfterMath} (Joint D/V/A) & 0.0537 & 0.0945 & \underline{0.729} & \underline{0.623} & \underline{0.970} & \underline{0.779} & \underline{0.831} \\
    \bottomrule
  \end{tabular*}
\end{table*}

\paragraph{Object average and final displacement error (ADE and FDE).}
ADE measures how far predicted object points are from their reference positions
on average across the future 21 frames. FDE measures the same error at the
final frame ($T=21$). For point $i$ at frame $t$, the 3D position error is
$e_{it}=\|\hat{\mathbf{x}}_{it}-\mathbf{x}_{it}\|_2$ in the initial camera
frame. We weight each error by the teacher's visibility estimate $w_{it}$.
\begin{align}
 \mathrm{ADE} &= \frac{\sum_{t=1}^{T}\sum_i w_{it}e_{it}}
                       {\sum_{t=1}^{T}\sum_i w_{it}}, \label{eq:obj-ade}\\
 \mathrm{FDE} &= \frac{\sum_i w_{iT}e_{iT}}
                       {\sum_i w_{iT}}. \label{eq:obj-fde}
\end{align}
For each metric, we average the clip scores equally, leaving out clips whose visibility weights
sum to zero in the frames used.

\paragraph{Moving-point F1 score (MoveF1).}
MoveF1 measures how well the model identifies which points on an object move during a clip. Let $d_{it}$ and $\hat d_{it}$ be point $i$'s reference and
predicted displacement vectors at frame $t$. Its maximum reference displacement
is $r_i=\max_t\|d_{it}\|_2$, and its maximum predicted displacement is
$\hat r_i=\max_t\|\hat d_{it}\|_2$. We classify the point as moving if reaches a distance of at least 0.02 from its starting position, measured in the coordinate units of the 3D reconstruction. For the resulting reference
set $M$ and predicted set $\hat M$, the moving-point F1 score is
\begin{equation}
 \mathrm{MoveF1}=\frac{2|M\cap\hat M|}{|M|+|\hat M|}.
 \label{eq:move-f1}
\end{equation}
Both missed moving points and points
incorrectly predicted to move lower the score. We assign one when both
sets are empty and zero when only one is empty.

\paragraph{Motion intersection over union (MoveIoU).}
MoveIoU measures whether the model assigns the right amount of motion
to each point. It compares peak displacements across all object points
using the following ratio.
\begin{equation}
 \mathrm{MoveIoU}=
 \frac{\sum_i\min(\hat r_i,r_i)}{\sum_i\max(\hat r_i,r_i)}.
 \label{eq:move-iou}
\end{equation}
For example, predicting half the reference peak displacement at every
point in a moving object gives a score of 0.5. 

\paragraph{Trajectory-vector overlap (TVO).}
TVO measures whether a moving point is displaced in the correct direction
and by the correct distance at each future frame. For two sequences
of 3D vectors $a=(a_t)_{t=1}^T$ and $b=(b_t)_{t=1}^T$, define
\begin{equation}
 O(a,b)=
 \frac{\sum_t c_t\min(\|a_t\|_2,\|b_t\|_2)}
      {\sum_t \max(\|a_t\|_2,\|b_t\|_2)},
 \label{eq:vector-overlap}
\end{equation}
where $c_t=\max(0,\cos(a_t,b_t))$ for nonzero vectors and $c_t=0$
if either vector is zero. For each reference moving point $i\in M$,
we compare the predicted displacement sequence $\hat d_i$ with its
reference $d_i$. The clip score averages these overlaps.
\begin{equation}
 \mathrm{TVO}=\frac{1}{|M|}\sum_{i\in M} O(\hat d_i,d_i).
 \label{eq:tvo}
\end{equation}

\paragraph{Velocity-vector overlap (VVO).}
VVO measures whether the model reproduces the direction and size of each
frame-to-frame step. We compute the steps as $\Delta d_{it}=d_{it}-d_{i,t-1}$
and $\Delta\hat d_{it}=\hat d_{it}-\hat d_{i,t-1}$, starting from
$d_{i0}=\hat d_{i0}=0$. Applying the same overlap to the step sequences gives
\begin{equation}
 \mathrm{VVO}=\frac{1}{|M|}\sum_{i\in M} O(\Delta\hat d_i,\Delta d_i).
 \label{eq:vvo}
\end{equation}
A prediction that reverses direction one frame late can have small
position error yet receive zero velocity overlap at the reversal.

\paragraph{Dynamics quality score (DQS).}
DQS combines moving-point detection with trajectory accuracy on reference
moving points. We take the geometric mean within each clip,
\begin{equation}
 \mathrm{DQS}=\sqrt{\mathrm{MoveF1}\,\mathrm{TVO}}.
 \label{eq:dqs}
\end{equation}
A high DQS means the model identifies which object points move and predicts how far and in which direction they move at each frame.

\section{Implementation and Training Details}
\label{sec:app-implementation}

\paragraph{Scene and action tokens.}
We encode the first RGB image ($320{\times}576$) with the frozen Wan2.1
VAE~\cite{wan2025wan} and its 3D pointmap with the frozen TrackCraft3R
pointmap VAE~\cite{nam2026trackcraft3r}.
In each of the 22 frames, we encode the left and right hands for a human
or the left and right grippers, each with its arm, for a robot. If only
one side is present, we pad the missing side and mask it in attention.
For each hand or gripper, we randomly sample 2048 locations as input to the the frozen TripoSG encoder~\cite{li2025triposg}. The trained action adapter then downsamples
from 1024 to 512 to 256 slots to use as conditioning.

\paragraph{Trajectory decoding and supervision.}
The D/V/A backbone represents each 22-frame clip with seven latent time steps.
We initialize three decoders from the same pretrained VAE decoder in
TrackCraft3R~\cite{nam2026trackcraft3r} and train these three decoders to predict displacement,
velocity, and acceleration respectively. To predict 3D point positions at each frame, we
add the predicted displacement to the initial pointmap. To compute velocity
and acceleration targets, we rescale the source frame indices to span
$[0,21]$ while preserving the relative time gaps between frames.

Following PointWorld~\cite{huang2026pointworld}, we give more weight to
points that move farther. Let $m$ be the distance a reference point moves
between two consecutive valid frames in normalized scene coordinates.
We use the motion weight $\sigma(5(m/0.003-1))$, where $\sigma$ is the
logistic function. We also weight the loss by point visibility and exclude
points on the human hand or robot gripper.

\paragraph{Optimization.}
We train all D/V/A models with AdamW and a weight decay of 0.01.
For the human model, we use a global batch size of 64 and a peak backbone
learning rate of $5.0{\times}10^{-5}$. For the robot and joint model, we use a global
batch size of 128 and a peak backbone learning rate of $7.07{\times}10^{-5}$.
The temporal decoders, prediction heads, and action adapter use $2$, $4$,
and $8$ times the backbone learning rate, respectively. We warm up the
learning rate for 50 updates, then
apply cosine decay.

\section{Downstream Experimental Protocols}
\label{app:downstream}

\paragraph{Recording and prediction.}
For each task in Fig.~\ref{fig:downstream}, we record two views of the
workspace with the same ZED~2 RGB-D camera. The scene recording contains
the target object with no hand present. We remove the object for the
gesture recording and ask the demonstrator to perform the intended motion.
We sample 22 gesture frames, fit MANO hand meshes, and place them in the
scene camera coordinates using the measured depth. The human D/V/A model takes the initial scene image and pointmap together
with these meshes and predicts the scene motion. A SAM3 mask on the initial
image identifies the tracks belonging to the target object.

\paragraph{From object tracks to robot motion.}
We transform the predicted tracks into the right-arm base frame using the
scene camera calibration. A
planner then converts the predicted object tracks into gripper motion. Figure~\ref{fig:downstream} shows a recorded
execution for each of the five tasks. These qualitative demonstrations
show how our model can be conditioned on gestures to guide robot motion.

\section{Hand-Pose Masking Protocol}
\label{app:masking}

We conduct a hand-pose masking experiment to evaluate our model when the hand poses are only partially available or are completely unavailable. The results are shown in
Table~\ref{app:hand-masking}. We use the same weights and initial
scenes for all the conditions. For the frames with masked hand inputs, we apply padding to the conditioning channels and exclude their surface tokens
from attention. In \emph{All available}, we keep every available hand pose.
In \emph{Random 25\%}, \emph{Random 50\%}, and \emph{Random 75\%},
we keep the initial poses and hide the poses in 5, 11, or 16 of the
21 future frames, respectively. We select these frames at random, and
each higher masking rate includes the frames hidden at the lower rate.
In \emph{Frame zero only}, we keep only the initial hand poses.
In \emph{All masked}, we hide hand poses in all 22 frames. On OOD Human, DQS drops from 0.468 with all poses available to 0.465 with 25\% masked and 0.450 with 50\% masked. Even with 75\% masked, DQS remains at 0.416. These results show that our model is able to retain most of its motion prediction accuracy when hand poses are partially missing. 

\input{tab/hand_masking}

\section{Comparison with Keypoint Conditioning}
\label{app:keypointablation}

We conduct an ablation study to evaluate encoding the hand motion using keypoint conditioning instead of surface conditioning. The keypoint encoding encodes
21 3D keypoints per hand, a common way to encode hands \cite{zimmermann2017learning}. Our approach encodes points
sampled from the posed hand mesh.

\begin{table}[h]
  \centering
  \small
  \setlength{\tabcolsep}{3pt}
  \caption{Model trained using keypoint conditioning compared to \textbf{AfterMath}.}
  \label{tab:keypoint-surface}
  \begin{tabular}{@{}lrrrr@{}}
    \toprule
    & \multicolumn{2}{c}{OOD Human} & \multicolumn{2}{c}{Human validation} \\
    \cmidrule(lr){2-3}\cmidrule(l){4-5}
    Metric & Keypoints & \textbf{AfterMath} & Keypoints & \textbf{AfterMath} \\
    \midrule
    Obj. ADE $\downarrow$ & 0.0901 & \textbf{0.0804} & \textbf{0.0445} & 0.0624 \\
    Obj. FDE $\downarrow$ & 0.2188 & \textbf{0.1770} & \textbf{0.0766} & 0.1107 \\
    TVO $\uparrow$        & 0.0987 & \textbf{0.275} & 0.3280 & \textbf{0.405} \\
    VVO $\uparrow$        & 0.0921 & \textbf{0.247} & 0.2467 & \textbf{0.341} \\
    MoveF1 $\uparrow$     & 0.4116 & \textbf{0.885} & 0.7002 & \textbf{0.923} \\
    MoveIoU $\uparrow$    & 0.1596 & \textbf{0.471} & 0.4632 & \textbf{0.590} \\
    DQS $\uparrow$        & 0.1891 & \textbf{0.468} & 0.4623 & \textbf{0.578} \\
    \bottomrule
  \end{tabular}
\end{table}

As shown in Table \ref{tab:keypoint-surface}, our full model scores higher on all five dynamics metrics on OOD Human
and has lower object ADE and FDE than the keypoint model. 
Encoding the surface pointcloud also gives human and robot actions a common geometric
representation. Given posed meshes in the scene coordinate frame, we
sample points from a human hand or a robot arm and gripper and pass them
through the same frozen TripoSG encoder. This lets us represent different
joint layouts without defining corresponding keypoints across embodiments.


\section{Dataset Curation and Preprocessing}
\label{app:curation}


\paragraph{Trajectory and Scene Reconstruction.}
We use TrackEverything~\cite{jain2026trackeverything} to process
sampled RGB sequences and generate dense 3D point trajectories
and visibility estimates on its native $96\times128$ grid.
The initial pointmap is obtained from the frame-zero depth
of the reconstructed scene, using VGGT-$\Omega$
geometry~\cite{wang2026vggt}.
SAM3~\cite{carion2026sam} provides actor and object masks.
For human interactions, object selection combines language
prompts, hand proximity, and point prompts.

\paragraph{Human Action Reconstruction.}
We reconstruct human hand meshes using
HaWoR~\cite{zhang2025hawor}. To align the reconstructed hands
with the scene geometry, we estimate a clip-level scale and
optimize bounded per-frame translations using teacher depth,
segmentation masks, and bidirectional RAFT optical
flow~\cite{teed2020raft}, while preserving the estimated
hand articulation.

\paragraph{Robot Action Reconstruction.}
Robot action geometry is obtained from recorded joint and
gripper states using embodiment-specific kinematic models.
We align the resulting meshes to the reconstructed scene
through camera calibration and scale estimation.
Each robot slot contains a complete arm and gripper,
with unused slots masked for single-arm embodiments.

\paragraph{Quality Filtering and Split Preservation.}
We apply dataset-specific filters based on initial geometry
quality, object and background support, visibility, motion,
and hand-fitting validity. Overlapping robot windows are
removed using temporal non-maximum suppression.
We preserve existing dataset split assignments, group
GigaHands by participant, and exclude reserved test
identities from training.

\section{Quantitative Results on Downstream Robot Tasks}
\label{app:downstream-success}

We repeated the five tasks in Fig.~\ref{fig:downstream}, randomizing the
starting configurations and hand poses across trials. As described in
Appendix~\ref{app:downstream}, the robot executes each task using the object
trajectories predicted from the demonstrated hand motion. We evaluate each task over five trials.
The robot successfully closed the laptop in 4 out of 5 trials and handed the bottle from
one arm to the other in 4 out of 5 trials. It succeeded in every trial on
the box-sliding, cup pick-and-place, and spill-wiping tasks.

%% file: tab/hand_masking.tex
\par\smallskip\noindent
\begin{minipage}{\columnwidth}
  \centering
  \footnotesize
  \setlength{\tabcolsep}{2pt}
  \captionof{table}{Hand-pose masking with the D/V/A model on 500 human validation clips and OOD Human.}
  \label{app:hand-masking}
  \begin{tabular*}{\linewidth}{@{\extracolsep{\fill}}lrrr@{}}
    \toprule
    Condition & Obj. ADE $\downarrow$ & Obj. FDE $\downarrow$ & DQS $\uparrow$ \\
    \midrule
    \multicolumn{4}{@{}l}{\textit{Human validation}} \\
    All available & 0.0624 & 0.1107 & 0.578 \\
    Random 25\% & 0.0630 & 0.1120 & 0.571 \\
    Random 50\% & 0.0640 & 0.1155 & 0.560 \\
    Random 75\% & 0.0668 & 0.1238 & 0.531 \\
    Frame zero only & 0.1129 & 0.1760 & 0.357 \\
    All masked & 0.0853 & 0.1668 & 0.222 \\
    \midrule
    \multicolumn{4}{@{}l}{\textit{OOD Human}} \\
    All available & 0.0804 & 0.1770 & 0.468 \\
    Random 25\% & 0.0806 & 0.1777 & 0.465 \\
    Random 50\% & 0.0816 & 0.1799 & 0.450 \\
    Random 75\% & 0.0849 & 0.1929 & 0.416 \\
    Frame zero only & 0.0965 & 0.2402 & 0.110 \\
    All masked & 0.0968 & 0.2408 & 0.100 \\
    \bottomrule
  \end{tabular*}
\end{minipage}
\par\smallskip